\documentclass[10pt,twocolumn,letterpaper]{article}
\usepackage[pagenumbers]{cvpr}
\usepackage[T1]{fontenc}

\definecolor{cvprblue}{rgb}{0.21,0.49,0.74}
\usepackage[pagebackref,breaklinks,colorlinks,allcolors=cvprblue]{hyperref}
\def\confName{CVPR}
\def\confYear{2027}
\newcommand{\method}{Bridge-WAM}
\newcommand{\pifive}{\ensuremath{\pi_{0.5}}}
\newcommand{\sg}{\operatorname{sg}}

\newcommand{\enabled}{\ensuremath{\checkmark}}
\newcommand{\disabled}{\ensuremath{\times}}
\title{Bridge-WAM: Bridging Predictive World Modeling and One-Step Vision-Language-Action Control}
\author{%
Yan Zhang, Zhiqiang Dong, Rongjian Xu, Kun Li, Guoqiang Wu\thanks{Corresponding author.}\\
{\normalsize School of Software, Shandong University.~~Jinan Luke Intelligent Technology Co., Ltd.}\\
{\small yannzhang9,zhiqiangdong12,xurongjian50@gmail.com}
{\small likun@luke-ei.com}
{\small guoqiangwu90@gmail.com}
}

\begin{document}
\maketitle
\begin{abstract}
Reducing action-generation steps is useful only if a robot policy retains high task success. We present \method{}, a framework for one-step vision-language-action control that combines predictive visual training with interval-based action generation. During adaptation, an auxiliary image expert predicts visual latents at multiple future horizons alongside an action expert. The experts share current-observation context, while a structured attention mask keeps future visual tokens outside the action path. To reduce iterative sampling cost, both branches learn MeanFlow interval velocities. Motivated by the evolution of future observations from the current scene, we center their Gaussian sources on current visual latents and available action context, respectively. Visual supervision shapes the shared representation during training; deployment uses only the context and action expert. Using LoRA adaptation of pretrained weights and training of added modules, \method{} achieves 98.5\% average success across four LIBERO suites with one action-expert call and 174.471\,ms median full-pipeline latency on an RTX 3090. Our ten-step LoRA-adapted \pifive{} reference records 86.75\% success and 526.721\,ms latency. The one-step operating point thus combines 11.75 percentage points higher recorded success with 66.9\% lower median latency. Flow-matching comparisons assess performance across sampling budgets. RoboTwin and a real-robot paper-cup task further characterize deployment scope.
\end{abstract}

\section{Introduction}
\label{sec:introduction}

Language-conditioned manipulation connects a goal description to physical changes in the scene. A deployed policy must make this connection within an inference budget: reducing generation steps is useful only if task success remains high. Vision-language-action (VLA) models transfer visual and linguistic knowledge to control~\cite{brohan2023rt2,kim2024openvla,black2024pi0,physicalintelligence2025pi05}, supported by increasingly diverse robot data~\cite{openx2023,octo2024}. Action imitation alone does not explicitly supervise future changes in objects and spatial relationships. Predicting future observations supplies a complementary training signal: the representation must account for how objects and their spatial relationships evolve along demonstrations, in addition to matching commands. Its deployment cost must nevertheless be considered alongside action-generation cost.

Video policies and world action models (WAMs) use future prediction either to guide inference or to provide training supervision~\cite{du2023unipi,wu2023gr1,yuan2026fastwam}. Fast-WAM establishes that visual co-training can remain useful when future generation is skipped at deployment~\cite{yuan2026fastwam}. We adopt this training-only, multi-horizon supervision principle. However, removing future-image generation does not itself make an action expert a one-step generator: iterative action refinement may remain. This motivates our question: how should predictive supervision, the generative objective, and source distributions be organized to support high-success action generation in one step?

We introduce \method{}, a shared-context framework for action learning and future visual prediction. A pretrained vision-language prefix encodes current images, the instruction, and robot state. An action expert predicts command chunks, while an image expert predicts future visual tokens. Both read the prefix, but attention isolates their suffixes. Future supervision therefore updates the context used for control without feeding future visual tokens into the action path. Prediction occurs in the VLA's visual token space, and deployment retains only the prefix and action expert. Our integration carries WAM-style training into pretrained VLA adaptation without requiring an inference-time visual planning loop.

Flow-based policies commonly use repeated flow-matching updates~\cite{black2024pi0,physicalintelligence2025pi05}. Physical deployment demands timely responses, making repeated expert evaluations a practical bottleneck. To reduce this iterative cost, both experts learn MeanFlow interval-averaged velocities~\cite{geng2025meanflow}, enabling one-step action generation while retaining predictive visual training.

A complementary choice concerns where generation starts. Our source design follows a temporal insight: \emph{future observations evolve from the current scene, making the present an informative starting point for predicting the future.} We center Gaussian sources on current visual latents and available action context, rather than using context-independent standard Gaussian sources. Scene and motion information thus enter initialization as well as conditioning; we hypothesize that this eases low-step prediction. Action-context initialization follows WarmPrior~\cite{kang2026warmprior}; current-image centering extends this principle to future-latent prediction.

These choices address what the shared context learns, how the action expert updates, and where that update starts. The visual expert's interval formulation serves joint training without an inference loop. Their combination must support successful control, beyond merely removing visual generation or reducing sampling calls. We therefore evaluate task success alongside realized inference cost.

Our contributions organize these learning signals for one-step control:
\begin{itemize}
    \item \textbf{Predictive VLA adaptation.} Training-only future-latent supervision shapes the context used by a pretrained action expert, following Fast-WAM's co-training principle.
    \item \textbf{Unified interval learning.} To reduce iterative sampling cost, both experts learn MeanFlow interval velocities, with point-flow alignment followed by interval learning, enabling one-step action generation.
    \item \textbf{Context-centered sources.} Motivated by temporal continuity, noisy current visual latents and action context anchor future prediction; the source ablation specifically assesses visual centering.
\end{itemize}

The visual-expert, MeanFlow, and visual-source ablations assess these choices; they do not separately establish the necessity of multiple horizons or independent gains from action centering and visual MeanFlow alone.

With LoRA adaptation and training of added modules, one-step \method{} records 98.5\% average LIBERO success at 174.471\,ms median full-pipeline latency. Our ten-step LoRA \pifive{} reference records 86.75\% at 526.721\,ms; the official ten-step version separately records 96.5\% success. The one-step result is within 0.25 percentage points of MolmoAct2's 98.75\%, the highest listed average. Component ablations and comparisons with flow matching at 1, 2, 5, and 10 steps assess this success--latency operating point. Equal-NFE comparisons examine low-step behavior, while different budgets test the practical value of refinement. RoboTwin and a real-robot paper-cup task assess execution in additional settings; recorded sequences illustrate trials rather than replace success-rate evidence.

\section{Method}
\label{sec:method}

\begin{figure*}[t]
    \centering
    \includegraphics[width=.92\textwidth]{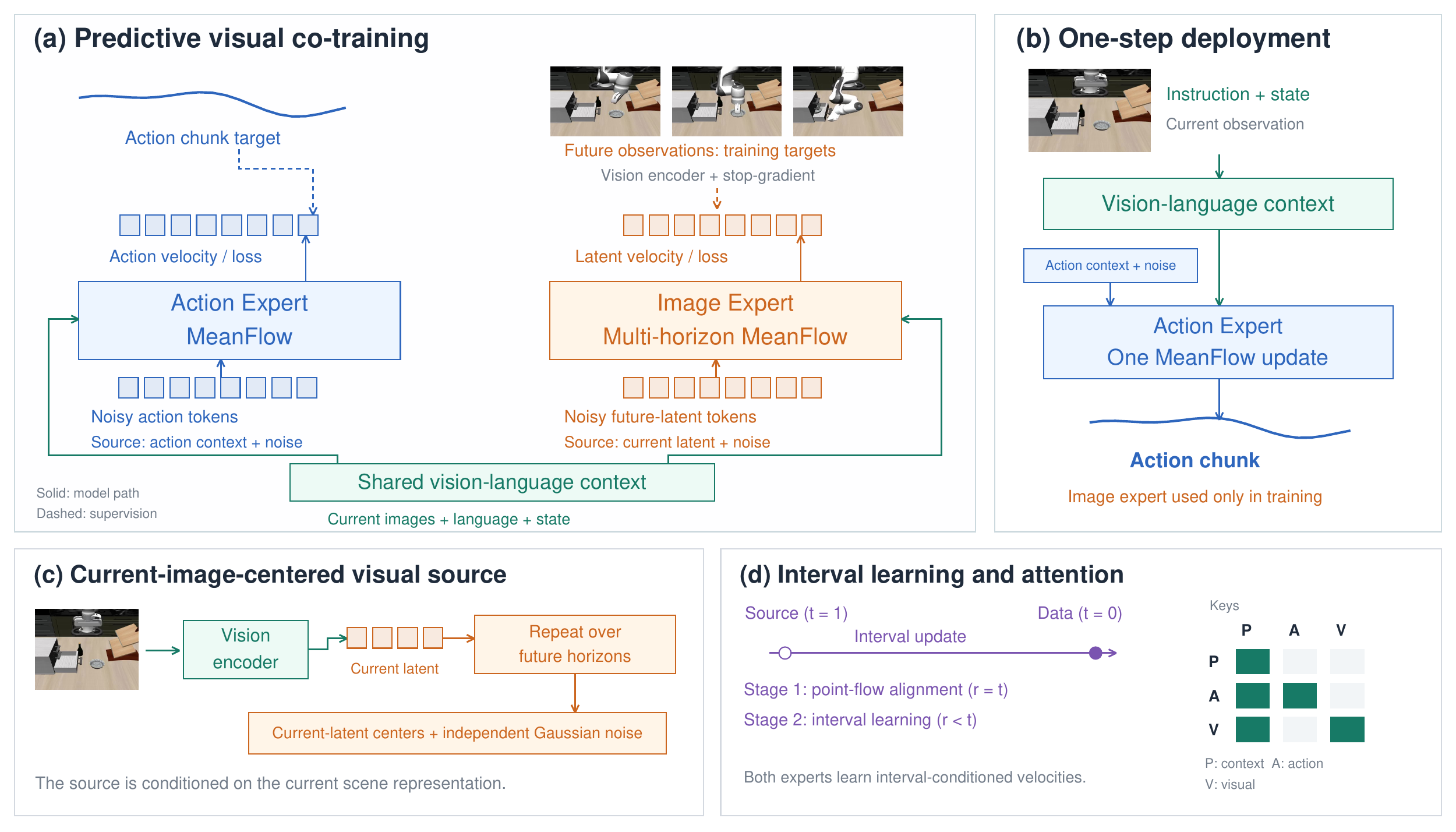}
    \caption{\textbf{Bridge-WAM framework.} (a) Action and image experts share current-observation context and learn action and multi-horizon visual velocities. Recorded future frames illustrate stop-gradient training targets, not generated predictions. Noisy inputs follow \cref{eq:path}. (b) Deployment uses only the context and action expert. (c) Sources combine current visual latents or available action context with Gaussian noise. (d) Both branches use interval conditioning; the mask isolates their suffixes. P, A, and V denote context, action, and visual tokens. Training-only predictive supervision follows Fast-WAM~\cite{yuan2026fastwam}.}
    \label{fig:framework}
\end{figure*}

\subsection{Problem Formulation and Overview}
At environment step \(k\), the policy receives multi-camera images \(I_k\), a language instruction \(\ell\), and current proprioception \(s_k\). We denote this available context by \(c_k=(I_k,\ell,s_k)\). The target action chunk is \(A_k^+=[a_k,\ldots,a_{k+H-1}]\). Let \(\bar A_k\) denote the available action context before this chunk is issued, expressed in the same normalized chunk coordinates; it contains no future target actions. Environment time \(k\) is distinct from the continuous flow times \(r,t\).

The framework combines shared predictive supervision (\cref{sec:architecture}), contextual sources (\cref{sec:sources}), and interval learning (\cref{sec:meanflow}). Training also accesses images at future offsets \(\Delta_1,\ldots,\Delta_K>0\) as supervision. Only current observations enter the conditioning prefix; \cref{fig:framework} shows how this supports predictive training and action-only deployment.

\subsection{Shared Context, Separate Prediction Tasks}
\label{sec:architecture}
\paragraph{Three token groups.}
Following the vision-language/action-expert design of the \(\pi\) family~\cite{black2024pi0,physicalintelligence2025pi05}, we add an image expert to the pretrained VLA. Prefix tokens \(P\) encode current images and a prompt containing language and proprioception; noisy action tokens \(A\) and future-latent tokens \(V\) form separate suffixes. Branch-specific projections handle their dimensions. Each layer uses the attention mask
\begin{equation}
\mathcal M =
\begin{bmatrix}
1 & 0 & 0\\
1 & 1 & 0\\
1 & 0 & 1
\end{bmatrix},
\qquad \text{token order }(P,A,V),
\label{eq:mask}
\end{equation}
where rows index queries and columns index keys; padding masks exclude invalid tokens. The prefix reads only itself. Each expert reads the prefix and its own suffix, making action output independent of future suffix tokens for fixed weights and inputs. Training couples the tasks through shared-prefix parameters. This mask makes the separation explicit: visual prediction can shape the learned context while the deployed action computation remains independent of the visual suffix.

\paragraph{Multi-horizon latent targets.}
Let \(E\) denote the vision embedding path and \(\operatorname{LN}\) feature-wise layer normalization. We construct
\begin{equation}
Z_k^{(j)}=\sg\!\left[\operatorname{LN}(E(I_{k+\Delta_j}))\right],
\qquad j=1,\ldots,K.
\end{equation}
Tokens from different cameras are grouped within each horizon, and horizons are concatenated into \(Z_k^+\). An embedding of \(\Delta_j\) is added to that horizon's noisy input tokens. All future horizons are processed together with within-branch attention. Validity masks exclude temporally padded targets and absent cameras from attention and loss reduction.

Target encoding has no gradients, although the encoder can change through current-observation training; it is not a frozen teacher. Prediction stays in visual token space and requires no pixel decoder. Camera tokens are grouped within each horizon before horizons are concatenated. A shared visual input projection and horizon embeddings preserve this layout while allowing the noisy predictions to attend across future offsets.

\paragraph{How visual supervision reaches the policy.}
Let \(\theta_s\) denote shared-prefix parameters and \(\theta_a,\theta_z\) the expert-specific parameters. Under \cref{eq:mask}, the shared update is
\begin{equation}
\nabla_{\theta_s}\mathcal L
=\lambda_a\nabla_{\theta_s}\mathcal L_a
+\lambda_z\nabla_{\theta_s}\mathcal L_z,
\label{eq:shared_gradient}
\end{equation}
where \(\mathcal L_b=\mathbb E[w_b e_b]\) denotes the weighted branch objective defined below, with \(w_b\) treated as constant during differentiation. The independent experts give \(\nabla_{\theta_a}\mathcal L_z=0\). Thus predictive supervision reaches the policy through shared context, not explicit visual planning. Shared gradients can conflict; transfer benefits require empirical evaluation.

\subsection{Context-Centered Source Distributions}
\label{sec:sources}
Future observations evolve from the current scene. We hypothesize that using it as a source anchor eases future prediction with few updates. For branch \(b\in\{a,z\}\), define
\begin{equation}
X_1^b=m_b(c_k,\bar A_k)+\epsilon_b,
\qquad \epsilon_b\sim\mathcal N(0,\mathbf I).
\label{eq:source}
\end{equation}
The visual center repeats current-image latents across horizons, while the action center uses available action context:
\begin{equation}
\begin{aligned}
m_z&=\operatorname{Repeat}_K\!\left(\sg[\operatorname{LN}(E(I_k))]\right),\\
m_a&=\bar A_k.
\end{aligned}
\end{equation}
Noise has unit covariance in the normalized action or visual coordinates, with independent perturbations across visual horizons. Both centers use only information available before prediction. During deployment, action context comes from available command history, not the unknown future target chunk.

Each conditional source is \(\mathcal N(m_b,\mathbf I)\), generally a mixture across contexts. Unlike conditioning alone, centering places scene information in the stochastic starting point itself. Its ablation isolates visual centering, not action-prior gains.

The supplement gives an endpoint-distance interpretation; centering does not guarantee better prediction or task success.

\subsection{Dual-Branch MeanFlow Learning}
\label{sec:meanflow}
The endpoints are \(X_0^a=A_k^+\) and \(X_0^z=Z_k^+\), with \(t=0\) denoting data and \(t=1\) the source. For each paired demonstration and sampled source,
\begin{equation}
X_t^b=(1-t)X_0^b+tX_1^b,
\qquad V^b=X_1^b-X_0^b.
\label{eq:path}
\end{equation}
Both experts share sampled flow times and interval parameterization, with separate states and supervision. The experts predict \(u_\theta^b(X_t^b,r,t;c_k)\) for \(0\leq r\leq t\leq1\), conditioned on point time \(t\) and interval length \(t-r\) through independent sinusoidal embeddings and MLPs. The visual branch also receives the horizon embeddings described above.

An instantaneous field describes motion at one flow time; an average field describes displacement over an interval. Along a trajectory \(\xi_\tau\) of the corresponding instantaneous field \(v^b\), with \(\xi_t=x\), the average velocity is
\begin{equation}
u^b(x,r,t;c_k)=\frac{1}{t-r}
\int_r^t v^b(\xi_\tau,\tau;c_k)\,d\tau .
\label{eq:average}
\end{equation}
Its limit as \(r\to t\) is the instantaneous velocity. The sampled endpoint difference \(V^b\) in \cref{eq:path} is a training velocity target; it need not equal the marginal field at every sample.

Following MeanFlow~\cite{geng2025meanflow}, we train the average-velocity network with the regression target
\begin{align}
\widehat U^b &= V^b-(t-r)D_tu_\theta^b,\label{eq:mf_target}\\
D_tu_\theta^b &\equiv
\left(\nabla_{X_t^b}u_\theta^b\right)V^b
+\partial_tu_\theta^b.\label{eq:jvp}
\end{align}
Here \(r\), the observation context, and the source endpoints are held fixed when taking the total derivative. The two suffixes are attention-isolated, so the derivative for each output depends on its own flow state and the shared fixed context, not on the other suffix state.

Let \(\|\cdot\|_{\mathrm{sup}}^2\) average over supervised positions and modeled dimensions, excluding invalid visual targets and absent cameras. The branch errors, detached regression weights, and joint objective are
\begin{align}
e_b&=\left\|u_\theta^b-\sg[\widehat U^b]\right\|_{\mathrm{sup}}^2,\\
w_b&=\sg\!\left[\min\!\left((e_b+\varepsilon)^{-p_b},M_b\right)\right],\label{eq:adaptive_weight}\\
\mathcal L&=\mathbb E\!\left[\lambda_a w_a e_a+\lambda_z w_z e_z\right].\label{eq:total}
\end{align}
Here \(\lambda_b\) are task coefficients, \(p_b\) are exponents, \(M_b\) are caps, and \(\varepsilon\) stabilizes the weights. Stop-gradient covers both weights and complete regression targets, including derivative corrections.

\subsection{Training Schedule}
\label{sec:training}
\paragraph{Point-flow alignment.}
Stage 1 fixes \(r=t\), making the correction in \cref{eq:mf_target} vanish. The new MeanFlow time pathway remains active, but its predictions are trained against ordinary flow velocities. This stage adapts the newly introduced time modules and visual projections together with the selected pretrained parameters.

\paragraph{Interval learning.}
Stage 2 starts from the aligned model and introduces nonzero intervals. Two sampled times are sorted to obtain \(r<t\). A fraction \(\rho\) of examples retains these intervals, while the others set \(r=t\); both branches share the same time pair. The point-flow examples retain local velocity supervision, while interval examples learn updates over larger time spans. Sampling distributions and training settings are specified separately from the model formulation.

\subsection{Action-Only Deployment}
\label{sec:deployment}
For a schedule \(1=t_N>\cdots>t_0=0\), initialize \(A_{t_N}=\bar A_k+\epsilon_a\) and update
\begin{equation}
A_{t_{i-1}}=A_{t_i}-(t_i-t_{i-1})
u_\theta^a(A_{t_i},t_{i-1},t_i;c_k).
\end{equation}
Inference skips image-expert evaluation and future-target encoding. The experts use the same current-observation context across action updates. Setting \(N=1\) yields \(A_0=A_1-u_\theta^a(A_1,0,1;c_k)\). Here NFE counts action-expert updates, excluding the single prefix evaluation. We use \(N=1\) for the reported full-model setting; larger budgets use the same update rule. The one-step prediction is conditioned on the full interval \((r,t)=(0,1)\). Its training target includes the interval correction, whereas ordinary flow matching learns instantaneous velocities. Thus one-step capability concerns the learned update, not just a shorter numerical integration schedule.

\paragraph{Closed-loop execution.}
The controller executes a fixed prefix of the predicted chunk, then replans from a new observation and action-context source. The execution horizon differs from prediction horizon \(H\) and NFE: changing it changes feedback frequency, not generation speed. The visual expert adds no deployment steps, and increasing its training horizons adds no deployed action tokens.

\section{Related Work}
\label{sec:related}

\paragraph{Semantic transfer to control.}
Open X-Embodiment and Octo study cross-robot data and adaptation~\cite{openx2023,octo2024}; RT-2 and OpenVLA transfer visual and linguistic knowledge to actions~\cite{brohan2023rt2,kim2024openvla}. The \(\pi\) family uses continuous-action flow experts~\cite{black2024pi0,physicalintelligence2025pi05}, while RDT-1B studies diffusion-based bimanual control~\cite{liu2024rdt}. OpenVLA-OFT and SmolVLA address adaptation and deployment efficiency~\cite{kim2025oft,shukor2025smolvla}. We integrate predictive supervision into a pretrained VLA and study its generative objective and source as separate design choices.

\paragraph{Future prediction and deployment.}
UniPi extracts control from generated video, UniSim learns interactive visual simulation, and GR-1 combines image and action prediction~\cite{du2023unipi,yang2023unisim,wu2023gr1}. Wan provides large-scale video generation models~\cite{wan2025}. Fast-WAM establishes training-time visual co-training without future generation at inference~\cite{yuan2026fastwam}; Faster-WAM retains compact inference-time future conditioning~\cite{zhao2026fasterwam}. We follow Fast-WAM's training-only, multi-horizon principle. Our integration uses pretrained VLA context and token-latent targets with dual-branch interval learning and contextual sources. The contribution concerns predictive adaptation for low-step control, not training-only prediction itself. The image expert is observation-conditioned, not an action-conditioned simulator.

\paragraph{Predictive representations.}
MAE reconstructs image content and I-JEPA predicts embedding targets~\cite{he2021mae,assran2023ijepa}; R3M and the visual-cortex study examine visual feature transfer to embodied tasks~\cite{nair2022r3m,majumdar2023vc1}. VLA-JEPA studies leakage-free future-latent learning with joint predictive and action objectives~\cite{sun2026vlajepa}. Our future-token objective accompanies downstream action adaptation, with both experts reading shared current-observation context. Future images are targets, not policy observations; their influence on control comes through updates to the shared parameters. Our distinction from joint predictive learning lies in the generative objective and source construction; deployment does not use generated future frames. MeanFlow and visual-source centering specify how that generative auxiliary task is learned.

\paragraph{Action generation and interval learning.}
Action chunking predicts extended commands~\cite{zhao2023act}. Diffusion Policy denoises action sequences~\cite{chi2023diffusionpolicy}, building on diffusion and sampling methods~\cite{ho2020ddpm,song2020ddim}. Flow matching and rectified flow learn transport fields~\cite{lipman2022flowmatching,liu2022rectified}; consistency and shortcut models pursue few-step generation~\cite{song2023consistency,frans2024shortcut}. MeanFlow learns interval velocities~\cite{geng2025meanflow}; MP1 and DM1 apply it to manipulation~\cite{sheng2025mp1,zou2025dm1}. We organize both experts of a predictive VLA around this formulation, deploying only the action branch. This integration does not introduce average velocity itself; it adapts interval learning to joint action and future-latent prediction.

\paragraph{Contextual sources and adaptation.}
WarmPrior anchors flow sources in recent actions~\cite{kang2026warmprior}, the principle inherited by our action source. Our visual source uses current observation tokens to initialize future-latent prediction; its control assesses visual centering within predictive co-training. LoRA~\cite{hu2021lora} adapts pretrained layers, with new projections and conditioning modules trained directly. We distinguish adaptation settings when interpreting policy comparisons.

\section{Experiments}
\label{sec:experiments}

We evaluate on LIBERO, RoboTwin, and one real-robot task. Recorded frames illustrate individual executions.

\subsection{Experimental Setup}
\label{sec:experimental_setup}
\begin{figure*}[!t]
\centering
\includegraphics[width=\linewidth]{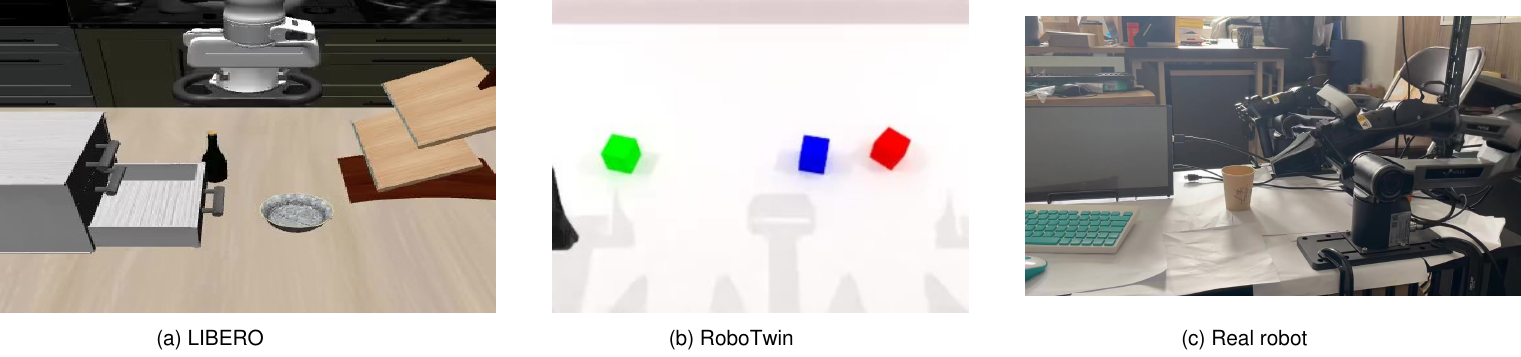}
\caption{Initial scenes: (a) LIBERO \texttt{KITCHEN\_SCENE4}, (b) RoboTwin \texttt{blocks\_ranking\_rgb}, and (c) real-robot paper-cup manipulation. Panels reuse the first frames of \cref{fig:execution_rollouts}; the real-robot image is an external view.}
\label{fig:experiment_setup}
\end{figure*}

\paragraph{Simulation benchmark.}
The main simulation benchmark is LIBERO~\cite{liu2023libero}, with results organized by its Spatial, Object, Goal, and Long suites. These suites test different combinations of object identity, scene arrangement, task goal, and sequential manipulation. \Cref{fig:experiment_setup} shows representative scenes across the three settings. 

\paragraph{Real-robot setting.}
Real-robot evaluation uses a six-axis Piper arm with two Orbbec Dabai cameras: one mounted on the arm and one providing an overhead view. The policy uses RGB from both cameras, without depth. Both methods are trained on the same 50 manually collected demonstrations for the single paper-cup task. The language instruction is \textit{``Pick up the paper cup''}. The task protocol also specifies a placement location: success requires placing the cup at that location, releasing the gripper, and visually confirming from camera observations that the cup remains upright.

\paragraph{Adaptation and evaluation.}
Pretrained weights use LoRA~\cite{hu2021lora}; added projections and conditioning modules are trained directly. LIBERO scores are evaluated in-house with ten trials per task. Methods share each benchmark's evaluation case list; seeds are listed in the supplement. We distinguish official \pifive{} from our LoRA-adapted reference, which also supplies the native ablation and latency baseline. Comparisons across policy families describe evaluated performance rather than uniformly matched adaptation budgets.

\paragraph{Bimanual evaluation.}
RoboTwin 2.0~\cite{chen2025robotwin} training uses a selected 2,500-demonstration subset, not the full dataset. We evaluate all 50 tasks for 20 trials each. The 20-task main-table display is a separate selection; complete results appear in the supplement.

\subsection{Main Results on LIBERO}
\label{sec:performance}
\Cref{tab:main} reports LIBERO success alongside the action-generation budget. We assess whether one-step generation retains high success, then measure its latency against iterative policies in \cref{sec:sampling_efficiency}.

\begin{table*}[!t]
\centering\small
\setlength{\tabcolsep}{7pt}
\caption{LIBERO success (\%), evaluated in-house. NFE counts action-expert calls per chunk, excluding context encoding; Avg. averages the four suites. NFE values are the inference settings used in our evaluations.}
\label{tab:main}
\begin{tabular}{lcccccc}
\toprule
Method & NFE & Spatial & Object & Goal & Long & Avg.\\
\midrule
\pifive{} (official)~\cite{physicalintelligence2025pi05} & 10 & 98 & 100 & 93 & 95 & 96.5 \\
\pifive{} (LoRA) & 10 & 88 & 96 & 85 & 78 & 86.75 \\
MolmoAct2~\cite{fang2026molmoact2} & 8 & 97 & 100 & 100 & 98 & 98.75 \\
$\pi_0$~\cite{black2024pi0} & 10 & 68 & 88 & 85 & 50 & 72.75 \\
SmolVLA~\cite{shukor2025smolvla} & 10 & 83 & 94 & 88 & 73 & 84.5 \\
VLA-JEPA~\cite{sun2026vlajepa} & 7 & 96 & 99 & 95 & 93 & 95.75 \\
X-VLA~\cite{zheng2025xvla} & 10 & 94 & 98 & 96 & 91 & 94.75 \\
\textbf{\method{}} & \textbf{1} & 98 & 100 & 99 & 97 & \textbf{98.5} \\
\bottomrule
\end{tabular}
\end{table*}

\paragraph{High success with one action-expert evaluation.}
\method{} records 98.5\% average success with one expert call. Official ten-step \pifive{} records 96.5\%, while our LoRA reference records 86.75\%. The official version contextualizes existing-policy performance; the LoRA version is the adaptation reference for ablation and timing. Our one-step average is 0.25 points below MolmoAct2's 98.75\%, with one rather than eight expert calls. The result highlights success at a low generation budget; wall-clock efficiency is measured separately. NFE excludes context encoding and input/output processing, so an eight- or ten-fold difference in calls is not itself an end-to-end speedup.

\paragraph{Task-suite behavior.}
The largest gap to LoRA \pifive{} is on Long: 19 percentage points. Against the official version, the full model matches Spatial and Object and improves Goal and Long by 6 and 2 points. This distinguishes the baseline versions and suggests examining sequential manipulation, but does not attribute gains to one mechanism. Component and sampling-budget comparisons provide the corresponding controls.

\begin{figure*}[!t]
\centering
\includegraphics[width=\linewidth]{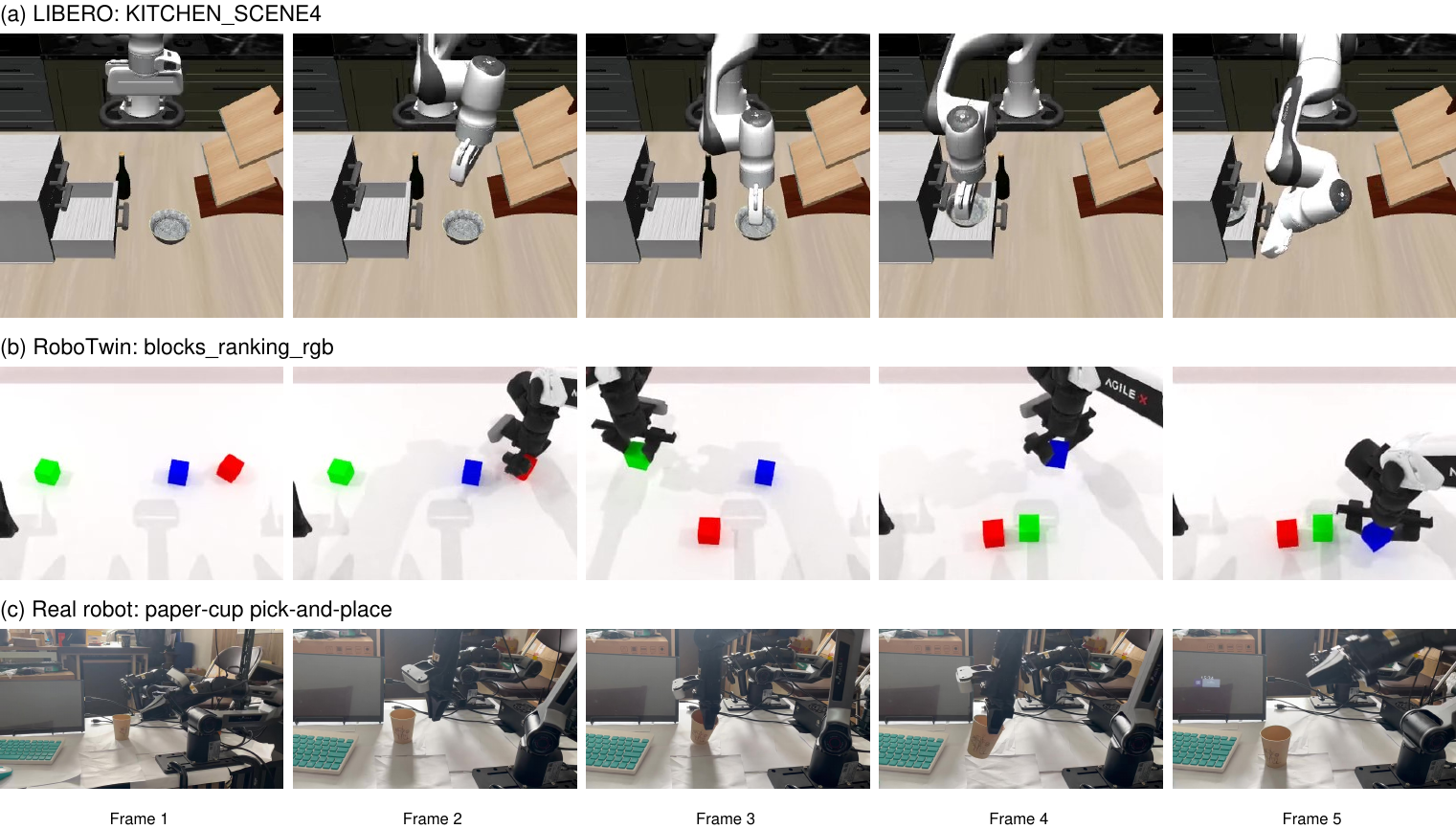}
\caption{Recorded successful executions, five frames per row. (a) LIBERO \texttt{KITCHEN\_SCENE4}: ``put the black bowl in the bottom drawer of the cabinet and close it''. (b) RoboTwin \texttt{blocks\_ranking\_rgb}: ``Place the red block, green block, and blue block in the order of red, green, and blue from left to right, placing in a row.'' (c) Real robot: ``Pick up the paper cup'', with placement required by the task protocol. Columns denote chronological frame order, not synchronized elapsed times. Images are recorded executions, not decoded model predictions.}
\label{fig:execution_rollouts}
\end{figure*}

\subsection{Component Ablations on LIBERO}
\label{sec:ablations}
\Cref{tab:components} reports the full model, three component-removal variants, and a native VLA reference. Visual co-training includes the image expert and its multi-horizon future-latent objective. Removing MeanFlow replaces interval-averaged velocity learning with instantaneous-velocity flow matching. Removing the visual source center retains the image expert, future targets, and loss weight, but starts its prediction from standard Gaussian noise instead of current-image latents plus noise.

\begin{table}[!t]
\centering\small
\setlength{\tabcolsep}{3pt}
\caption{Core LIBERO ablations. V: visual expert and future supervision; M: MeanFlow; C: current-image-centered visual source. \enabled{} and \disabled{} indicate inclusion and removal. A dash denotes that the visual source is not applicable when its prediction branch is absent. Success is reported in percent. Rows without MeanFlow use ten sampling steps; the full model uses one.}
\label{tab:components}
\begin{tabular}{p{0.45\linewidth}cccc}
\toprule
Variant & V & M & C & Success (\%)\\
\midrule
\method{} & \enabled & \enabled & \enabled & 98.50 \\
w/o visual expert & \disabled & \enabled & --- & 95.75 \\
w/o MeanFlow & \enabled & \disabled & \enabled & 97.00 \\
w/o visual source center & \enabled & \enabled & \disabled & 97.25 \\
\pifive{} & \disabled & \disabled & --- & 86.75 \\
\bottomrule
\end{tabular}
\end{table}

We interpret component-removal results alongside their sampling budgets: the MeanFlow and FM rows use different numbers of expert evaluations. Removing the visual expert lowers the recorded average by 2.75 points, while removing its source center lowers it by 1.25. These test predictive co-training as a package and visual centering, respectively; the source is inapplicable without the expert. They do not isolate horizon count, action-prior gains, or visual MeanFlow alone, nor establish that future prediction is the only useful auxiliary task.

These drops are not an additive decomposition of the total gain: the components interact through shared training, and the controls do not form a full factorial study. The ten-step FM variant is 1.5 points below the one-step full model. This is an operating-budget comparison, not an equal-NFE isolation of the objective; \cref{fig:sampling_efficiency} supplies equal-NFE results and their non-monotonic behavior.

\subsection{Sampling Efficiency}
\label{sec:sampling_efficiency}
\begin{figure}[!t]
\centering
\includegraphics[width=\linewidth]{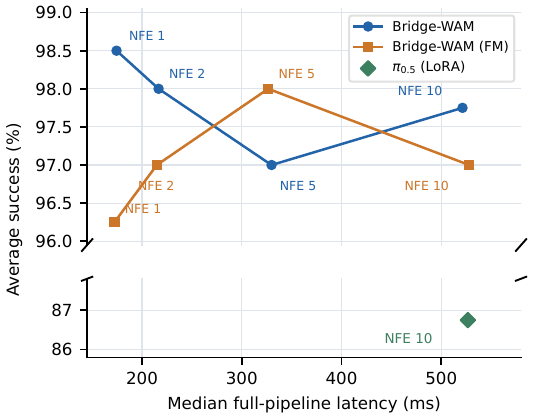}
\caption{LIBERO success--latency measurements. Points show four-suite average success against full-pipeline median latency per action chunk, including image processing, prefix computation, and flow inference; labels give NFE. Lines connect measured settings, without assuming monotonic success. The diamond is the ten-step LoRA-adapted \pifive{} baseline. The broken vertical axis preserves visibility of the high-success operating points.}
\label{fig:sampling_efficiency}
\end{figure}

\Cref{fig:sampling_efficiency} compares measured success--latency operating points at \(N\in\{1,2,5,10\}\). The FM variant retains visual supervision and source construction while learning instantaneous rather than interval velocities.

One-step \method{} records 98.5\% success at 174.471\,ms median full-pipeline latency. Ten-step LoRA \pifive{} records 86.75\% at 526.721\,ms: an 11.75-point success difference and 66.9\% lower median latency (3.02$\times$ speedup). These are evaluation point estimates.

At one step, FM records 96.25\% at 172.385\,ms. Similar latency but a 2.25-point success difference indicates that the advantage concerns low-step generation, not faster individual expert calls. FM's highest measured success is 98.0\% at five steps and 326.497\,ms; the one-step full model is 0.5 points higher and 46.6\% lower in latency. However, at five steps FM exceeds the full model (98.0\% versus 97.0\%). The result is a favorable one-step operating point, not superiority at every NFE.

Simulation and real-robot inference use RTX 3090 GPUs. Timing covers data input through action output; image processing and prefix computation remain even when sampling is shortened. At ten steps, the full model records 97.75\% success and FM records 97.0\%; these equal-budget comparisons complement the one-step-versus-five-step operating-point comparison. The supplement reports full-pipeline and flow-only median/P95 values. The measured full-pipeline speedup, rather than the call ratio alone, characterizes deployment cost; the image expert is excluded from inference.

\paragraph{Where latency is reduced.}
Flow-only median latency falls from 392.514\,ms for LoRA \pifive{} to 39.873\,ms for one-step \method{}, an 89.8\% reduction. The smaller full-pipeline reduction, 66.9\%, reflects remaining image, context, and processing work. Full-pipeline P95 falls from 539.91 to 184.725\,ms. These latency percentiles are not success-rate confidence intervals. The ten-fold call reduction therefore does not imply a ten-fold system speedup.

\subsection{Bimanual Evaluation on RoboTwin}
\label{sec:robotwin_results}
\Cref{tab:robotwin} displays 20 tasks at equally spaced ranks in the alphabetically sorted 50-task list, independently of success. The mean covers all 50 tasks; the supplement specifies the selection rule and complete results.

\begin{table}[!t]
\centering\footnotesize
\setlength{\tabcolsep}{3pt}
\renewcommand{\arraystretch}{1.12}
\caption{\method{} success on RoboTwin Easy (\%), trained on a selected demonstration subset. Twenty tasks are selected at equally spaced ranks in the sorted 50-task list, independently of results. The mean equally weights all 50 task rates; complete per-task results are listed in the supplement.}
\label{tab:robotwin}
\resizebox{\linewidth}{!}{%
\begin{tabular}{lc@{\hspace{4mm}}lc}
\toprule
Task & Success & Task & Success\\
\midrule
adjust\_bottle & 65 & place\_cans\_plasticbox & 75 \\
blocks\_ranking\_size & 40 & place\_dual\_shoes & 20 \\
click\_bell & 80 & place\_mouse\_pad & 25 \\
handover\_block & 20 & place\_object\_stand & 65 \\
hanging\_mug & 0 & place\_shoe & 40 \\
move\_pillbottle\_pad & 50 & put\_object\_cabinet & 40 \\
move\_stapler\_pad & 10 & scan\_object & 20 \\
pick\_diverse\_bottles & 55 & stack\_blocks\_three & 50 \\
place\_a2b\_right & 55 & stack\_bowls\_three & 55 \\
place\_bread\_skillet & 70 & turn\_switch & 35 \\
\midrule
\multicolumn{3}{l}{All 50 tasks (macro-average)} & 56.0 \\
\bottomrule
\end{tabular}%
}
\end{table}

Training on the selected subset yields 56.0\% macro-average success on RoboTwin Easy. This characterizes the selected-data regime; baseline records are retained in the supplement.

\paragraph{Execution examples.}
\Cref{fig:execution_rollouts}(a,b) illustrates LIBERO and RoboTwin trials selected separately from the tabular subset. Quantitative rates use all evaluation trials.

\subsection{Real-World Evaluation}
\label{sec:real_world}
\Cref{tab:real_robot} reports 20 trials per method under the same initial conditions in one scene. \method{} succeeds in 18 of 20 trials (90\%), compared with 19 of 20 (95\%) for \pifive{}. Mean policy inference latency decreases from 536.84 to 176.36\,ms, a 67.1\% reduction (3.04$\times$ inference speedup), with one fewer successful trial. This task-specific success--latency trade-off does not establish broader generalization.

\begin{table}[!t]
\centering\footnotesize
\setlength{\tabcolsep}{3pt}
\caption{Real-robot paper-cup pick-and-place. Latency is mean policy inference time, distinct from the median reported for LIBERO in \cref{fig:sampling_efficiency}.}
\label{tab:real_robot}
\begin{tabular*}{\linewidth}{@{\extracolsep{\fill}}lcccc@{}}
\toprule
Method & Successes & Trials & Rate (\%) & Mean (ms)\\
\midrule
\pifive{} & 19 & 20 & 95 & 536.84 \\
\method{} & 18 & 20 & 90 & 176.36 \\
\bottomrule
\end{tabular*}
\end{table}

\begin{samepage}
\Cref{fig:execution_rollouts}(c) shows approach, grasp, lift, and placement. Success requires release and placement, not lifting alone; all trials determine the reported rate.\par
\end{samepage}

\paragraph{Scope across settings.}
LIBERO supplies policy and sampling-budget comparisons; RoboTwin adds selected-data bimanual coverage; the cup task tests physical execution. Success rates are not directly comparable across environments. The real-robot five-point gap is one trial out of 20, supporting a task-specific latency trade-off. Shared test lists aid comparison; repeated-seed evaluation is needed to quantify variability and establish broader robustness.

The design separates two questions: contextual sources anchor where prediction begins, while interval learning determines the update. Current-state anchoring does not assume an unchanged future; visual targets still supervise scene evolution. Likewise, additional sampling steps do not consistently improve success, so deployment budgets should follow the measured success--latency trade-off.

\section{Conclusion}
\method{} integrates predictive supervision into pretrained VLA adaptation, dual-branch MeanFlow, and contextual sources for high-success one-step control. With LoRA adaptation and training of added modules, it records 98.5\% LIBERO success at 174.471\,ms median latency, versus 86.75\% and 526.721\,ms for ten-step LoRA \pifive{}. Equal-NFE and varying-budget comparisons characterize this operating point without showing superiority at every budget. Visual prediction remains a training signal; deployment uses the direct action path. RoboTwin Easy success averages 56\% over 50 tasks, with additional single-task real-robot evidence. Broader task coverage and repeated-seed evaluation are needed to establish robustness.

\clearpage
\section*{LLM Usage Statement}
We used ChatGPT/Codex as assistive tools during the research and manuscript preparation. Their roles included helping organize the paper structure, suggesting revisions for clarity and readability, checking grammar and spelling, organizing references, assisting with figure layout, and assisting with implementation and debugging. All suggestions and revisions were reviewed by the authors. The research ideas and core methodological design were conceived independently by the authors, without assistance from AI tools. The authors determined the experimental design, conducted the experiments, and interpreted the findings. The quantitative results reported in the tables and figures come from the authors' experiments and evaluation records. The authors are responsible for the accuracy, originality, and final content of the paper.

{\small
\bibliographystyle{ieeenat_fullname}
\bibliography{bridge_wam}
}
\end{document}